\documentclass[11pt]{article}
\usepackage[a4paper,margin=2.5cm]{geometry}
\usepackage[T1]{fontenc}
\usepackage[utf8]{inputenc}
\usepackage{lmodern}
\usepackage{amsmath,amssymb}
\usepackage{booktabs}
\usepackage{graphicx}
\usepackage{natbib}
\usepackage[hidelinks]{hyperref}
\hypersetup{pdftitle={A short-context count model predicts the entropy estimate of a small transformer on BWT-blocked text},pdfauthor={Alessio Langiu}}
\usepackage{xurl}

\title{A short-context count model predicts the entropy estimate of a small transformer on BWT-blocked text}
\author{Alessio Langiu \\ \textit{CNR-ISMAR, Institute of Marine Sciences, Italy} \\ \texttt{alessio.langiu@cnr.it}}
\date{}

\newcommand{\bpob}{bits per original byte}

\begin{document}
\maketitle

\begin{abstract}
Reversible transforms of a text leave its entropy unchanged but change what an estimator can exploit. We read the cross-entropy reached by a small byte-level transformer as an entropy estimate of text block-sorted with the Burrows--Wheeler transform (BWT), and we show that it can be predicted from a count-based estimate of the same stream. For block sizes from 64\,KiB to 16\,MiB on enwik8, at 0.86M and 3.3M parameters, the transformer estimate after 80k training steps equals, within 0.02 \bpob{}, an order-3 PPM estimate plus an offset fixed by a single trained block size. With order and offset frozen before the test, we predicted four new block sizes with mean absolute error 0.0075 \bpob{} at 3.3M parameters, and four block sizes of a second corpus (PG-19) with 0.0065, against 0.11 and 0.10 for a constant predictor. The offset moves with model size ($-0.376$, $-0.394$ and $-0.414$ \bpob{} at 0.86M, 3.3M and 12.9M parameters), and so does its dependence on the block size; at 12.9M parameters the frozen prediction misses the 64\,KiB block by 0.042.
\end{abstract}

\section{Introduction}

The entropy rate of a stationary source is the limit of the per-symbol code length of its optimal code, and most practical estimates of the entropy of natural text come from a predictor, whose code length is an upper bound: human guessing \citep{shannon1951prediction,cover1978convergent}, $n$-gram models \citep{brown1992estimate} and, more recently, neural language models \citep{koplenig2025human,deletang2024language}. Other estimates are not bounds: match-length statistics of Lempel--Ziv type \citep{kontoyiannis1998nonparametric} and code lengths of compressors extrapolated in the sample size \citep{schurmann1996entropy,takahira2016entropy}. Comparisons of estimators on sequences with memory \citep{gao2008estimating} show that the ranking of estimators depends on the regime, that is on the sample size and on the dependence structure of the source \citep{degregorio2024entropy,calcagnile2026benchmark}, and that a learned predictor and a classical one can estimate different quantities on the same data \citep{blancoromero2025machine}.

A reversible transform of the text does not change its entropy, but it does change the regime seen by an estimator. The Burrows--Wheeler transform \citep{burrows1994block} is the case with a theory: applied to blocks of $B$ bytes, it groups the symbols that precede the same context, so that order-$k$ structure of the text becomes local structure of the output \citep{effros2002universal,manzini2001analysis}. Learned predictors trained on compressed byte streams behave very differently from one compression method to another \citep{lester2024training}, which makes a transformed stream a controlled change of regime for a neural estimator.

In this paper we show that, for models of 0.86M and 3.3M parameters at a fixed training budget, the entropy estimate that a small byte-level transformer reaches on BWT-blocked text can be predicted, block size by block size, from a count-based estimate of the same stream: it equals the estimate of an order-3 PPM model built from counts on the training stream, plus an offset $\delta$ that, within 0.02 \bpob{}, does not depend on the block size and is fixed by training a single cell. We froze order and offset before the test. The main contributions of this paper are the following.
\begin{itemize}
\item \textbf{The prediction.} At 3.3M parameters on enwik8, we predicted four new block sizes between 128\,KiB and 8\,MiB with mean absolute error (MAE) 0.0075 \bpob{}; on a second corpus (PG-19) the same procedure gave 0.0065, and on four blocks at 0.86M parameters 0.0123. A constant predictor, which assigns the calibration cell to every block, errs by 0.10 to 0.15.
\item \textbf{The offset with scale.} The offset grows in magnitude by about 0.02 \bpob{} per fourfold increase in parameters, from $-0.376$ to $-0.414$, and the slope of the residual in $\log B$ rises from $-0.0034$ to $+0.0049$ \bpob{} per doubling of the block. At 12.9M parameters the frozen prediction holds at 16\,MiB (error $-0.003$) and misses the 64\,KiB block by 0.042.
\item \textbf{The order.} Orders 2, 3 and 4 predict almost equally well (MAE 0.0100, 0.0091 and 0.0106 over eight blocks), so the order of the anchoring count model is not identified by these data; on enwik8, order 3 is the order at which the count model itself has the lowest test code length at every block size.
\end{itemize}

The paper is organised as follows. In Section~\ref{sec:estimators} we define the two estimators on block-sorted text and place the comparison among related studies. In Section~\ref{sec:setup} we describe data, models and the protocol. In Section~\ref{sec:results} we give the results by block size, corpus, model size and order, together with the control estimators. Finally, in Section~\ref{sec:discussion} we discuss what the offset measures and the limits of the evidence.

\section{Entropy estimators on block-sorted text}
\label{sec:estimators}

\subsection{Block-sorted text}

Let $x$ be a byte string and $B$ a block size. The stream $\mathrm{BWT}_B(x)$ is obtained by cutting $x$ into consecutive blocks of $B$ bytes and replacing each block by its Burrows--Wheeler transform together with the index needed to invert it. The map is a bijection, so $\mathrm{BWT}_B(x)$ has the same information content as $x$ and any code for the transformed stream is a code for the text. Inside a block, the transform sorts the symbols by the context that follows them; the symbols followed by a long common context are adjacent in the sorted order and form runs over a small alphabet. Larger blocks make longer runs and a more homogeneous output; the boundaries between blocks break the sorted order and reset it.

All code lengths are reported in \emph{\bpob{}} (bpob): the total code length in bits assigned to the transformed test stream, header bytes included, divided by the number of bytes of the original test text. On the identity transform this is the usual bits per byte; across transforms it is comparable because the denominator does not change.

\subsection{The count estimator}

The count estimator is a PPM model \citep{cleary1984data} of order $k$ with escape method C \citep{moffat1990implementing}, used as a static mixture without exclusion. Counts are collected once on the transformed training stream and are not updated on the test. For a context $c$ of length $j\le k$, let $n(c,a)$ be the number of occurrences of $c$ followed by byte $a$ in the training stream, $n(c)=\sum_a n(c,a)$ and $u(c)$ the number of distinct bytes seen after $c$. With $p_{-1}(a)=1/256$ and $c'$ the context $c$ without its oldest byte,
\begin{equation}
p_j(a\mid c)=\frac{n(c,a)+u(c)\,p_{j-1}(a\mid c')}{n(c)+u(c)}\quad\text{if } n(c)>0,\qquad p_j(a\mid c)=p_{j-1}(a\mid c')\quad\text{otherwise}.
\label{eq:ppm}
\end{equation}
The estimate $\mathrm{PPM}_k(B)$ is $-\sum_t \log_2 p_k(y_t\mid y_{t-k}\cdots y_{t-1})$ over the transformed test stream $y=\mathrm{BWT}_B(x_{\mathrm{test}})$, divided by the number of bytes of the original test text, in bpob. It is a plug-in cross-entropy, not the output of an adaptive compressor: it measures how much order-$k$ structure of the training stream transfers to the test stream.

\subsection{The neural estimator}

The neural estimator is the test cross-entropy of a decoder-only byte transformer trained by next-byte prediction on the transformed training stream. The test stream is scored in consecutive non-overlapping windows of 256 bytes, each read with the context available inside the window, and the per-byte log-loss is converted to bpob. Since the model defines a probability on every window, this cross-entropy is the code length of an arithmetic code driven by the model, and therefore, in expectation, an upper bound on the entropy rate of the transformed stream, and through the bijection of the text \citep{deletang2024language}. The bound is loose for two reasons that are fixed across the experiments: the context is limited to the window, and the model is trained for a fixed number of steps.

We test whether the neural estimate $T(B)$ is a function of the count estimate,
\begin{equation}
T(B)=\mathrm{PPM}_k(B)+\delta,
\label{eq:law}
\end{equation}
with $\delta$ independent of $B$ for a fixed model size, corpus and training budget. If Eq.~\eqref{eq:law} holds, one trained block size fixes $\delta$ and the estimates for all other block sizes follow from counts.

\subsection{Related studies}

Table~\ref{tab:neighbours}, in the appendix, places the comparison among recent studies that compare entropy estimators on sequences. Four of them evaluate estimators against a known reference (certified or analytical entropy rates, or a NIST predictor). Where learned predictors appear, they are general sequence models applied to synthetic data \citep{blancoromero2025machine} or to untransformed text \citep{koplenig2025human}. The closest in spirit are the studies that read the code length of a compressor as a function of a size parameter, the sample length in \citet{schurmann1996entropy}, \citet{takahira2016entropy} and \citet{gordon2026compression}, and the study of \citet{leyvaacosta2026empirical}, whose control estimator separates the contribution of block structure from that of algorithmic information. Here the size parameter is the BWT block. No entropy is known: the reference is a count model, and what we predict is the output of a trained network.

A separate line of work relates transformers to $n$-gram statistics. Transformer language models with hard or sparse attention can represent any $n$-gram model exactly \citep{svete2024transformers}, and rules built from $n$-gram statistics of the training data reproduce many next-token predictions of transformers trained on natural text \citep{nguyen2024understanding}. During training, networks fit low-order statistics of the data before higher-order ones \citep{belrose2024neural,rende2024distributional}. Those studies look at what a transformer predicts or learns; here the two quantities are code lengths of the same test stream, and one is predicted from the other.

\section{Data and experimental setup}
\label{sec:setup}

\paragraph{Corpora.} The first corpus is enwik8 \citep{mahoney2011large}, the first $10^8$ bytes of an English Wikipedia dump. The second is built from PG-19 \citep{rae2020compressive}: the texts of the first training shard of the Hugging Face mirror \texttt{emozilla/pg19}, in row order, UTF-8 encoded and joined by newlines. For both corpora the first 95\,MiB are cut into contiguous training, validation and test splits of 85, 5 and 5\,MiB. The test split is never seen in training, by the transformer or by the count model. The SHA-256 of both corpus files is recorded with the code.

\paragraph{Models and training.} The transformer is a decoder-only model following nanoGPT \citep{karpathy2022nanogpt} with byte vocabulary, 4 layers, 4 heads, context 256 and no dropout. Three widths give the three model sizes: 128 (858,880 parameters, ``0.86M''), 256 (3,290,624, ``3.3M'') and 512 (12,872,704, ``12.9M''). Training uses AdamW with learning rate $3\times10^{-4}$, weight decay 0.1, 200 warm-up steps, a cosine schedule over 80,000 steps, batch 32 and gradient clipping at 1. One step reads 8,192 bytes, so 80k steps are 7.35 passes over the training split; at 3.3M parameters the run costs $1.4\times10^{16}$ FLOPs, forward and backward, attention included. Learning rate and schedule are the same at every size.

\paragraph{Cells.} A cell is one setting (corpus, model size, block size $B$), trained on $\mathrm{BWT}_B$ with one or more seeds. On enwik8 at 3.3M there are nine block sizes, the powers of two from 64\,KiB to 16\,MiB; three of them (128\,KiB, 1\,MiB and 8\,MiB) have three seeds and the others one. At 0.86M there are five block sizes (64\,KiB, 512\,KiB, 1\,MiB, 4\,MiB, 16\,MiB), at 12.9M three (64\,KiB, 1\,MiB, 16\,MiB), and on PG-19 at 3.3M five (128\,KiB, 512\,KiB, 1\,MiB, 2\,MiB, 8\,MiB), each with one seed. The count estimates $\mathrm{PPM}_k(B)$ for $k=0,\dots,6$ are computed on CPU for every block size and corpus. Each split is transformed separately. Since the test split has 5\,MiB, at $B=8$ and 16\,MiB the test stream is the same single block, and the two cells differ only in the training stream.

\paragraph{Protocol.} We identified the form of Eq.~\eqref{eq:law} and the order $k=3$ on the exploratory block sizes of enwik8 at 3.3M (64\,KiB, 256\,KiB, 4\,MiB and 16\,MiB), together with the calibration cell at 1\,MiB. From then on every test followed the same steps, each recorded in the author's version history before the corresponding cells were trained, with the times listed in the archive of the code: train the 1\,MiB cell, set $\delta=T(1\,\mathrm{MiB})-\mathrm{PPM}_3(1\,\mathrm{MiB})$, write the predictions $\hat T(B)=\mathrm{PPM}_3(B)+\delta$, train the test cells, and compare. The criterion, also written in advance, was an error of at most 0.03 \bpob{} on every test block. The confirmatory sets are four new block sizes on enwik8 at 3.3M (128\,KiB, 512\,KiB, 2\,MiB, 8\,MiB), four on enwik8 at 0.86M, four on PG-19 at 3.3M and two on enwik8 at 12.9M. At 0.86M and 12.9M the test cells are new, but three of the four block sizes at 0.86M and both at 12.9M are exploratory block sizes of the 3.3M model, and the confirmatory block of 8\,MiB shares its test stream with the exploratory block of 16\,MiB.

\paragraph{Control estimators.} Each prediction is compared with three controls. The \emph{constant} control assigns the calibration value $T(1\,\mathrm{MiB})$ to every block. The \emph{zero-cell} control takes $\delta$ from the other corpus, so that no cell of the target corpus is trained. The \emph{interpolation} control predicts each block from the two trained neighbours by linear interpolation in $\log B$, and needs two cells instead of one.

\section{Results}
\label{sec:results}

\subsection{Block size}

\begin{figure}[t]
\centering
\includegraphics[width=0.55\textwidth]{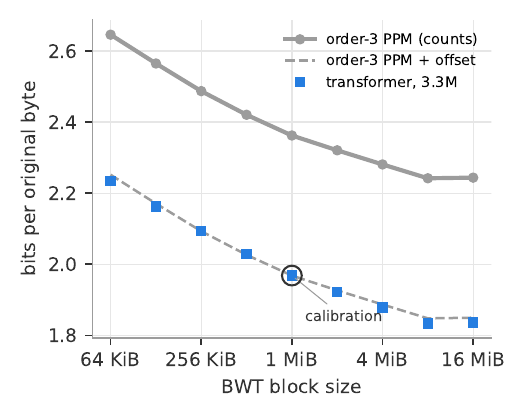}
\caption{Count estimate (order-3 PPM) and neural estimate (3.3M parameters, 80k steps) on enwik8 against BWT block size. The dashed line is the count estimate shifted by the offset fixed at the circled 1\,MiB cell.}
\label{fig:estimates}
\end{figure}

Table~\ref{tab:blocks} gives the two estimates at every block size on enwik8, and Figure~\ref{fig:estimates} shows them at 3.3M parameters. The count estimate $\mathrm{PPM}_3$ falls from 2.646 to 2.244 \bpob{} between 64\,KiB and 16\,MiB, and the transformer estimate falls from 2.233 to 1.836; the difference between the two stays within 0.02 of $-0.394$. On the four confirmatory block sizes the frozen prediction has MAE 0.0075 and maximum error 0.0142, against 0.109 for the constant control. On the exploratory block sizes, where the form was found, the MAE is 0.0106. The three seeds of a cell differ by at most 0.0017 \bpob{}, less than a quarter of the MAE of the prediction.

The residuals have a sign pattern: positive or near zero between 256\,KiB and 1\,MiB, negative at the ends, with $-0.018$ at 64\,KiB and $-0.014$ at 8 and 16\,MiB. The residuals at 8 and 16\,MiB are almost equal because the two cells share the test stream.

\begin{table}[t]
\centering
\small
\caption{Estimates on enwik8 (\bpob{}) by BWT block size. PPM-$k$: count estimate of order $k$. Transformer: neural estimate after 80k steps at three model sizes; superscripts give the number of seeds averaged at 3.3M. Predicted: $\mathrm{PPM}_3(B)+\delta$ with $\delta=-0.3939$ fixed at 1\,MiB; error: measured minus predicted at 3.3M. Role: calibration, exploratory or confirmatory block.}
\label{tab:blocks}
\begin{tabular}{lcccccccrr}
\toprule
 & & \multicolumn{3}{c}{count estimate} & \multicolumn{3}{c}{transformer} & & \\
\cmidrule(lr){3-5}\cmidrule(lr){6-8}
Block & Role & PPM-2 & PPM-3 & PPM-4 & 0.86M & 3.3M & 12.9M & Predicted & Error \\
\midrule
64\,KiB & expl. & 2.7212 & 2.6456 & 2.6700 & 2.2784 & 2.2334$^{1}$ & 2.1893 & 2.2517 & $-0.0183$ \\
128\,KiB & conf. & 2.6443 & 2.5647 & 2.5850 & -- & 2.1627$^{3}$ & -- & 2.1708 & $-0.0081$ \\
256\,KiB & expl. & 2.5723 & 2.4869 & 2.5039 & -- & 2.0944$^{1}$ & -- & 2.0930 & ${+}0.0014$ \\
512\,KiB & conf. & 2.5099 & 2.4204 & 2.4336 & 2.0538 & 2.0292$^{1}$ & -- & 2.0265 & ${+}0.0028$ \\
1\,MiB & cal. & 2.4557 & 2.3621 & 2.3723 & 1.9862 & 1.9682$^{3}$ & 1.9478 & 1.9682 & (cal.) \\
2\,MiB & conf. & 2.4157 & 2.3205 & 2.3289 & -- & 1.9215$^{1}$ & -- & 1.9266 & $-0.0051$ \\
4\,MiB & expl. & 2.3779 & 2.2808 & 2.2878 & 1.8922 & 1.8781$^{1}$ & -- & 1.8869 & $-0.0087$ \\
8\,MiB & conf. & 2.3409 & 2.2418 & 2.2470 & -- & 1.8337$^{3}$ & -- & 1.8479 & $-0.0142$ \\
16\,MiB & expl. & 2.3417 & 2.2436 & 2.2500 & 1.8492 & 1.8357$^{1}$ & 1.8262 & 1.8497 & $-0.0140$ \\
\bottomrule
\end{tabular}
\end{table}

\subsection{Corpus}

On PG-19 the offset fixed at 1\,MiB is $-0.4008$, within 0.007 of the enwik8 value, although the count estimates of the two corpora differ by 0.08 to 0.12 \bpob{} at the same block size (2.444 against 2.362 at 1\,MiB). The frozen predictions for the four test blocks have MAE 0.0065 and maximum error 0.0145, against 0.102 for the constant control (Table~\ref{tab:prediction}). The enwik8 offset applied to PG-19 without training any PG-19 cell gives MAE 0.0103: at this model size and budget, and on these two corpora, the offset is close to a property of the model and the transform rather than of the corpus.

\begin{table}[t]
\centering
\small
\caption{Prediction tests. $\delta$ is fixed on the 1\,MiB cell of each setting; MAE and maximum absolute error are over the test blocks; the constant control assigns the 1\,MiB value to every test block.}
\label{tab:prediction}
\begin{tabular}{lllcrccc}
\toprule
Corpus & Model & Blocks & $n$ & $\delta$ & MAE & Max & Constant (MAE) \\
\midrule
enwik8 & 3.3M & exploratory & 4 & $-0.3939$ & 0.0106 & 0.0183 & 0.153 \\
enwik8 & 3.3M & confirmatory & 4 & $-0.3939$ & 0.0075 & 0.0142 & 0.109 \\
enwik8 & 0.86M & confirmatory & 4 & $-0.3760$ & 0.0123 & 0.0185 & 0.148 \\
enwik8 & 12.9M & confirmatory & 2 & $-0.4144$ & 0.0225 & 0.0420 & 0.182 \\
PG-19 & 3.3M & confirmatory & 4 & $-0.4008$ & 0.0065 & 0.0145 & 0.102 \\
\bottomrule
\end{tabular}
\end{table}

\subsection{Model size}

\begin{figure}[t]
\centering
\includegraphics[width=0.55\textwidth]{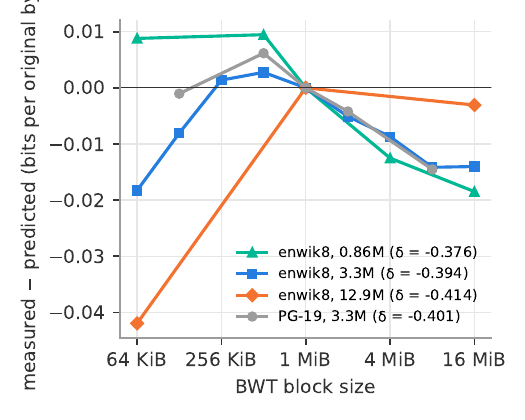}
\caption{Residual of the one-cell prediction (measured minus $\mathrm{PPM}_3(B)+\delta$) against block size, for three model sizes on enwik8 and for PG-19 at 3.3M. Each $\delta$ is fixed at 1\,MiB, where the residual is zero by construction.}
\label{fig:scale}
\end{figure}

The offset depends on the model size: $-0.3760$ at 0.86M, $-0.3939$ at 3.3M and $-0.4144$ at 12.9M parameters, about $-0.02$ \bpob{} for each fourfold increase (Figure~\ref{fig:scale}). At 0.86M the frozen prediction meets the criterion on all four test blocks, with MAE 0.0123 and maximum error 0.0185. At 12.9M it does not: the error is $-0.003$ at 16\,MiB and $-0.042$ at 64\,KiB, beyond the criterion of 0.03.

The residuals in Figure~\ref{fig:scale} change slope with model size. At 0.86M they decrease with the block size, by $-0.0034$ \bpob{} per doubling of $B$ in a least-squares fit on the three block sizes common to all model sizes (64\,KiB, 1\,MiB, 16\,MiB); at 3.3M the slope is $+0.0005$, and at 12.9M $+0.0049$. Equivalently, the gain from a larger model is not uniform across block sizes: from 3.3M to 12.9M the estimate improves by 0.044 at 64\,KiB and by 0.010 at 16\,MiB, and from 0.86M to 3.3M by 0.045 and 0.013.

\subsection{Order of the count model}

\begin{figure}[t]
\centering
\includegraphics[width=0.55\textwidth]{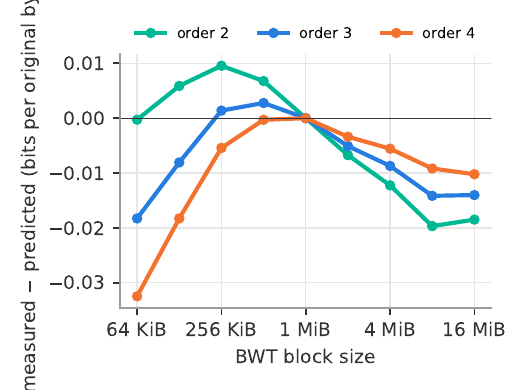}
\caption{Residual of the one-cell prediction on enwik8 at 3.3M parameters (seed means) when the count model has order 2, 3 or 4.}
\label{fig:order}
\end{figure}

Replacing order 3 by order $k$ in Eq.~\eqref{eq:law}, with $\delta_k$ fixed at 1\,MiB, gives MAE over the eight other blocks of enwik8 (3.3M, seed means) of 0.0308 for $k=1$, 0.0100 for $k=2$, 0.0091 for $k=3$, 0.0106 for $k=4$, 0.0130 for $k=5$ and 0.0197 for $k=6$ (Figure~\ref{fig:order}). On PG-19 the values for $k=2,3,4$ are 0.0128, 0.0065 and 0.0072. Order 3 is best on both corpora, but the margin over orders 2 and 4 is of the size of the residuals themselves, and the eight blocks of enwik8 include the four exploratory ones on which order 3 was chosen, so the data do not identify the order. On enwik8, order 3 is also the order at which the count estimate itself is lowest among $k=0,\dots,6$, at every block size (orders 2 to 4 in Table~\ref{tab:blocks}); on PG-19, order 4 is lower by 0.017 to 0.031 \bpob{} at every block size, and order 3 still predicts best.

\subsection{Controls}

The constant control has MAE between 0.10 and 0.18 \bpob{} on the five rows of Table~\ref{tab:prediction}, eight to sixteen times the MAE of the prediction. The zero-cell control on PG-19 (0.0103) is less accurate than the one-cell prediction (0.0065) but uses no cell of the corpus at all. Interpolation in $\log B$ between two trained neighbours, on the four confirmatory blocks of enwik8 at 3.3M, gives MAE 0.0071: more accurate than the one-cell prediction on the three interior blocks (0.0017 against 0.0053) and less accurate at 8\,MiB (0.023 against 0.014): beyond the 5\,MiB of the test split the estimate flattens, and a line in $\log B$ between 4 and 16\,MiB misses it. With $\delta_3$ fixed on any one of the nine blocks, the MAE on the other eight ranges from 0.0068 (calibration at 128\,KiB) to 0.0125 (at 64\,KiB).

\section{Discussion}
\label{sec:discussion}

\paragraph{What the offset measures.} The count estimate sees only order-3 contexts collected once on the training stream; the transformer sees up to 256 preceding bytes of the test stream and adapts within the window. On block-sorted text the most useful long context is local: inside a block the output is a sequence of runs whose symbol distribution changes slowly along the sorted order, and a predictor that reads the recent window can follow it, while a static count model cannot. We read the offset $\delta$, about 0.39 \bpob{} at 3.3M parameters, as the size of this advantage. We have not tested this reading, and on the untransformed text the gap between the transformer and the best static count model (order 6) is of similar size, $-0.35$ \bpob{}. Eq.~\eqref{eq:law} says that at 0.86M and 3.3M parameters the offset does not depend on how long the runs are. The larger model gains most on the smallest block, possibly because block boundaries are frequent there and the sorted order is reset most often.

\paragraph{Relation to entropy-rate estimates.} The estimates here are upper bounds on the entropy rate of the transformed stream, and through the bijection of the text. They are not good estimates of the entropy of English: on the untransformed enwik8 test split the same 3.3M model reaches 1.644 \bpob{} (mean of three seeds), against 1.968 on the 1\,MiB block-sorted stream, and the count estimate of order 6 reaches 1.994; xz and bzip2 compress the raw test split to 2.163 and 2.254 \bpob{}. Indeed, the block-sorted stream is a harder regime for a window-limited model, because the context of each byte in the text is scattered in the output.

\paragraph{Limits.} The evidence is for one transform family, two English corpora, one depth and number of heads, one training budget apart from a single check at 320k steps, one learning rate, a context of 256 bytes and a test split of 5\,MiB, which no block larger than 4\,MiB subdivides. The offset depends on the budget: at 1\,MiB and 3.3M parameters, training for 320k instead of 80k steps lowers the estimate from 1.968 to 1.945, and the offset from $-0.394$ to $-0.417$. Only the 3.3M cells on enwik8 have repeated seeds; the 0.86M, 12.9M and PG-19 cells have one seed each, so their errors include seed variation, which at 3.3M is below 0.002. The largest model has 12.9M parameters, and at that size the prediction with a constant offset fails on the smallest block. The order of the count model is not identified. Whether the offset keeps moving by about 0.02 \bpob{} per fourfold increase in parameters, and whether its dependence on $B$ keeps steepening, is a question for larger models and budgets.

\section{Conclusions}

In this paper we have shown that, on BWT-blocked text and for byte-level transformers of 0.86M and 3.3M parameters, the entropy estimate reached after a fixed training budget is, within 0.02 \bpob{}, the estimate of an order-3 count model plus an offset, and the offset is fixed by a single trained block size. With order and offset frozen in advance, the prediction of new cells had MAE 0.0075 \bpob{} on enwik8 at 3.3M parameters, 0.0065 on PG-19 and 0.0123 at 0.86M, while a constant predictor errs by 0.10 to 0.15. Orders 2 to 4 predict almost equally well, so the order of the count model is not identified. The offset moves by about 0.02 \bpob{} per fourfold increase in parameters, and at 12.9M parameters its dependence on the block size can no longer be neglected on the smallest block. It would be interesting to extend the measurement to larger models, longer training and other context-sorting transforms, to determine whether the anchoring of a neural estimate to a count estimate is a property of small models or of the transform.

\section*{Data availability}
The code that builds the corpora, trains the models and computes the count estimates, the per-cell result files, the frozen prediction files and the scripts that produce every table, figure and number of this paper from those files are available at \url{https://doi.org/10.5281/zenodo.25456923}.

\section*{Use of generative AI}
The experimental code, the analysis scripts and a first draft of the text were written with the assistance of Claude Opus (Anthropic), used through Claude Code under the author's direction. Literature classification for the choice of related studies used Qwen and Claude models. The author designed the study, checked every number against the result files and is responsible for the content.

\section*{Acknowledgements}
The author thanks Filippo Mignosi for introducing the author to the question of training language models on compressed and transformed text.

\bibliographystyle{plainnat}
\bibliography{refs}

\clearpage
\appendix
\section{Neighbouring studies}
\begin{table}[h]
\centering
\small
\caption{Recent studies comparing entropy estimators on sequences, and this work.}
\label{tab:neighbours}
\begin{tabular}{p{3.0cm}p{4.1cm}p{3.8cm}p{3.3cm}}
\toprule
Study & Estimators & Data & Reference or control \\
\midrule
\citet{takahira2016entropy} & compressors, extrapolated in the data length & 20 corpora, six languages, up to 7.8\,GB & fitted extrapolation function \\
\citet{degregorio2024entropy} & classical plug-in and bias-corrected estimators & binary and undersampled Markov sequences & known entropy (bias, variance) \\
\citet{koplenig2025human} & statistical to neural language models & 41 multilingual text collections & comparison across models \\
\citet{blancoromero2025machine} & CNN-LSTM, GPT-2, NIST SP 800-90B predictors & binary autoregressive sequences & NIST predictors \\
\citet{calcagnile2026benchmark} & ApEn, SampEn, permutation, plug-in, NSRPS & orbits of interval maps & certified Kolmogorov--Sinai entropy \\
\citet{leyvaacosta2026empirical} & compression vs.\ BDM/CTM & binary strings & control estimator (BDMId) \\
\citet{gordon2026compression} & compression ratio vs.\ prefix length & 36 processes & analytical entropy rates \\
This work & order-$k$ PPM counts vs.\ byte transformer (0.86M--12.9M) & enwik8 and PG-19, BWT in blocks of 64\,KiB--16\,MiB & constant, other-corpus offset, two-cell interpolation \\
\bottomrule
\end{tabular}
\end{table}

\end{document}